\documentclass[
    aps,
    amsmath,
    amssymb,
    reprint,
    superscriptaddress,
    11pt,
    showkeys
]{revtex4-2}

\usepackage[
    a4paper,
    left=1.5cm,
    right=1.5cm,
    top=2cm,
    bottom=2.5cm
]{geometry}

\usepackage{fancyhdr}

\usepackage{setspace}
\usepackage{lineno}
\usepackage{graphicx}
\usepackage{dcolumn}
\usepackage{bm}
\usepackage{float}
\usepackage{mathtools}
\usepackage{comment}
\usepackage{algorithm}
\usepackage{algpseudocode}
\usepackage[table]{xcolor}
\usepackage[english]{babel}
\usepackage[utf8]{inputenc}
\usepackage{soul}
\usepackage[normalem]{ulem}
\usepackage{todonotes}
\usepackage{booktabs}
\usepackage{multirow}
\usepackage{rotating}
\usepackage{adjustbox}

\usepackage[hidelinks]{hyperref}

\definecolor{darkergreen}{RGB}{0,128,0}
\definecolor{revcolor}{rgb}{1.0,0.0,0.0}

\usepackage{etoolbox}

\begin{document}

\title{Attention- and Graph-based Deep Learning for Multiparametric Neuroimaging Analysis of Autism Spectrum Disorder}

\author{Giuseppe Antonio Motisi}
% \email{giuseppeantonio.motisi@phd.unipi.it}
\affiliation{Department of Physics, University of Pisa, Pisa, Italy}
\affiliation{Istituto Nazionale di Fisica Nucleare (INFN), Sezione di Pisa, Pisa, Italy}

\author{Gianmarco Tiddia}
\affiliation{Istituto Nazionale di Fisica Nucleare (INFN), Sezione di Cagliari, Monserrato, Italy}
\affiliation{Department of Physics, University of Cagliari, Monserrato, Italy}

% CA: proposta
\author{Francesca Lizzi}
\email{francesca.lizzi@pi.infn.it}
\affiliation{Istituto Nazionale di Fisica Nucleare (INFN), Sezione di Pisa, Pisa, Italy}

\author{Francesca Mainas}
\affiliation{Department of Computer Science, University of Pisa, Pisa, Italy}

\author{Sara Calderoni}
\affiliation{Department of Clinical and Experimental Medicine, University of Pisa}
\affiliation{IRCSS Fondazione Stella Maris}

\author{Alessandra Retico}
\affiliation{Istituto Nazionale di Fisica Nucleare (INFN), Sezione di Pisa, Pisa, Italy}

\author{Piernicola Oliva}
\affiliation{Department of Physics, University of Pisa, Pisa, Italy}
\affiliation{Istituto Nazionale di Fisica Nucleare (INFN), Sezione di Pisa, Pisa, Italy}

\date{\today}

% Line numbering
%\linenumbers

\begin{abstract}
\vspace{3em}
Autism Spectrum Disorder (ASD) is a complex neurodevelopmental condition characterized by atypical social interaction, restricted and repetitive behaviors, and differences in sensory and perceptual experience, that has been associated with alterations in both brain morphology, structure and functional connectivity. Magnetic Resonance Imaging (MRI) is well suited to identifying candidate biomarkers of ASD, because its multiparametric nature allows both aspects to be studied. It has been shown that a joint fusion approach improves classification performance, and that post-hoc explainability methods identify biological meaningful alterations in functional connectivity and structural features. Since then, attention-based architectures (Transformers) and graph neural networks (GNNs) have emerged as promising approaches in neuroimaging, offering both improved classification performance and model-intrinsic interpretability. Here, we introduce a joint fusion model that evaluates the integration of transformers and GNNs for binary ASD classification. We use a Feature Tokenizer Transformer for the structural branch, and a Graph Attention Network for analysing the functional connectivity as a sparsified graph, showing that such approach significantly improves classification performance, achieving an AUC of 0.83 $\pm$ 0.03. Additionally, we compared post-hoc explanation with respect to the previous joint fusion implementation.
\end{abstract}


\maketitle

\onecolumngrid

\section{Introduction}
\label{sec:intro}

Most MRI-based methods for classifying Autism Spectrum Disorders use a single data modality, focusing either on structural brain measures or on functional connectivity~\cite{eslami2021,santana2022}. These approaches include conventional machine-learning methods, such as linear models and support vector machines~\cite{abraham2017}, as well as deep-learning methods~\cite{heinsfeld2018}. Among deep-learning approaches, graph neural networks represent functional connectivity as a graph, allowing them to explicitly model relationships between brain regions~\cite{parisot2018,ktena2018,li2021}. Despite these advances, reliable classification across multiple acquisition sites remains challenging. Differences in acquisition protocols, scanners, participant characteristics, and sample sizes introduce substantial variability across sites~\cite{dimartino2014,dimartino2017}: this variability is not necessarily related to the underlying biology and can therefore reduce model performance and generalizability~\cite{abraham2017,fortin2018}. Since structural and functional measures describe complementary aspects of brain organization, combining them may provide a more complete representation for ASD classification~\cite{saponaro2024}.

In this regard, multimodal learning aims to combine information from different data modalities. One way to implement it is through fusion, choosing the appropriate strategy~\cite{baltrusaitis2019,saponaro2024}. Among the fusion approaches, joint fusion learns modality-specific representations while training the encoders and classification head together~\cite{baltrusaitis2019}. By using the classification objective to guide representation learning across all modalities, joint fusion can capture complementary information from structural and functional data~\cite{saponaro2024}.

In addition to classification performance, understanding which features influence model predictions is an important challenge in neuroimaging research. This is essential both for interpreting model behaviour and gaining insight into brain organization~\cite{farahani2022,munroe2024}. Explainable artificial intelligence (XAI) methods can identify the brain regions, structural measures, and functional connections that contribute to predictions. Common approaches include SHapley Additive exPlanations (SHAP)~\cite{lundberg2017} or gradient-based attribution methods~\cite{simonyan2014,sundararajan2017}. However, high predictive performance does not necessarily imply that model explanations are reliable or biologically meaningful~\cite{adebayo2018,munroe2024}. Feature importance may vary across data splits, model architectures, and acquisition sites. Therefore, explanations should be evaluated for both stability and agreement across different interpretability methods before biological conclusions are drawn.

Previously, Saponaro et al.~\cite{saponaro2024} introduced the Joint Fusion (JF) model for binary ASD classification. JF combines structural and functional information using two separate multilayer perceptron (MLP) encoders and a shared classification head, which are trained jointly. Although the model learns separate representations for each modality, both encoders have limitations. The functional branch processes connectivity features as a flat vector and does not explicitly model relationships between brain regions. Similarly, the structural branch does not account for interactions between structural features. These limitations motivate the development of architectures that better reflect the characteristics of each modality while retaining the joint-fusion approach.

In this study, we propose the Joint Fusion++ (JF++) model, an extension of JF that replaces the MLP encoders with attention-based architectures designed for the two data modalities. The functional branch uses a Graph Attention Network (GAT)~\cite{veličković2018,brody2022} to model relationships between brain regions using the subject's functional connectome. The structural branch uses a Feature Tokenizer Transformer (FT-Transformer)~\cite{gorishniy2023}, based on the Transformer architecture~\cite{vaswani2023}, to learn interactions between structural measures. We also investigate graph sparsification using a $k$-nearest-neighbour (kNN) strategy to determine whether removing weaker connections improves classification performance. To evaluate model interpretability, we apply SHAP~\cite{lundberg2017} explainability method to both architectures and compare explanations with the one shown in~\cite{saponaro2024}. Finally, we compared JF and JF++ models in terms of performance and explainability.

\section{Materials and Methods}
\label{sec:materials_and_methods}

\subsection{Dataset and preprocessing}
\label{subsec:data}

We used resting-state functional MRI (rs-fMRI) and T1-weighted structural MRI (T1w-MRI) data from the Autism Brain Imaging Data Exchange (ABIDE) I and II datasets~\cite{dimartino2014,dimartino2017}, which combine neuroimaging data collected across multiple international sites. The final cohort comprised 1,383 male participants from 35 acquisition sites, classified as autistic (ASD; class 1) or typically developing (TD; class 0). Resting-state fMRI data were preprocessed using the Configurable Pipeline for the Analysis of Connectomes (C-PAC)~\cite{craddock2013}, whereas T1w-MRI data were processed using the \texttt{recon-all} pipeline in FreeSurfer v7.4.1~\cite{fischl2012}.

In this study, we reused features previously computed for the JF model analysis and therefore further details on participant selection, preprocessing, feature extraction, and harmonisation are provided in Saponaro et al.~\cite{saponaro2024} study.
Specifically, structural features were derived from T1w-MRI using the Desikan-Killiany-Tourville atlas \cite{Klein2012}, yielding $221$ structural features per participant. Functional time series were extracted from rs-fMRI using the Harvard-Oxford atlas \cite{frazier2005, makris2006}. Functional connectivity (FC) was then computed for each participant using pairwise Pearson correlation between regional time series. Only the upper triangular elements of each FC matrix were retained and flattened into a one-dimensional feature vector of dimension $5253$. The resulting features were then harmonised using the NeuroHarmonizer library~\cite{pomponio2020, serra2023}.

\subsection{Proposed architecture}
\label{subsec:model}
\begin{figure}[!h]
    \centering
    \includegraphics[width=\linewidth]{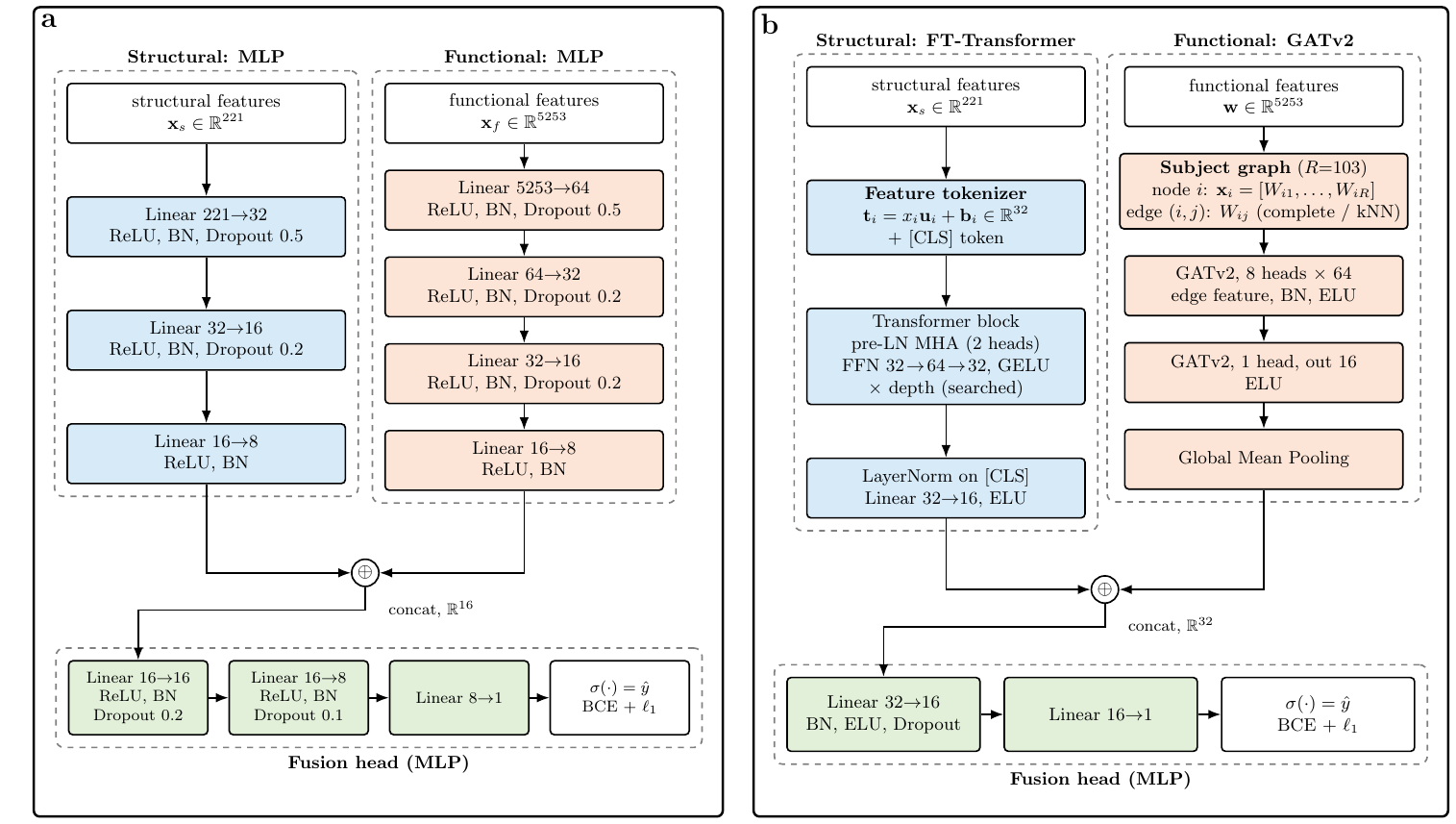}
    \caption{Architectures of the two joint-fusion models evaluated in this study. (a) JF: Two multilayer perceptron (MLP) encoders independently process structural and functional-connectivity features, obtained by vectorizing the upper triangular portion of the $103 \times 103$ connectivity matrix. The resulting 8-dimensional embeddings are concatenated and passed to an MLP classification head. (b) JF++: An FT-Transformer encodes the structural features by treating each feature as a token and incorporating a learnable $[\mathrm{CLS}]$ token. Functional connectivity is modeled using a GATv2 network operating on a subject-specific graph, in which nodes represent connectivity profiles and edge weights encode functional connectivity. The resulting 16-dimensional embeddings from the two modalities are concatenated and passed to an MLP classification head.}
    \label{fig:models}
\end{figure}

Following the original Joint Fusion implementation~\cite{saponaro2024}, reported in Figure~\ref{fig:models}a, we have a branch for functional features and one for structural one, both connected to a final classification head. As shown in Figure~\ref{fig:models}b, the~\textit{structural branch} is a Feature Tokenizer Transformer (FT-Transformer)~\cite{gorishniy2023} that maps each scalar feature to a learned token through a feature-specific linear embedding. A learnable \texttt{[CLS]} token is prepended, and the tokens pass through one Transformer block with two attention heads. The final \texttt{[CLS]} embedding summarizes the morphology of the participant, and its attention over the feature tokens gives a per-feature importance score. In the~\textit{functional branch}, each participant is represented  by a graph whose nodes are the brain regions defined in the Harvard-Oxford atlas. The feature vector of a node is the connectivity profile of that region, and each edge carries the corresponding connectivity value as an attribute, resulting in an undirected weighted graph. A two-layer Graph Attention Network (GATv2~\cite{brody2022}, GAT~\cite{veličković2018}) with eight heads and edge attributes updates the node representations, and a mean readout gives a graph embedding. The GNN architecture was implemented using PyTorch Geometric~\cite{fey2019} (version 2.5.1). The two branch embeddings are concatenated and passed to the original fusion head. JF++ is trained with the same loss, early stopping and nested-search protocol as JF.

\paragraph{Sparsification}

Sparsification is a crucial step in graph analysis of functional connectivity, as many of the connections computed via Pearson correlations are noisy and spurious. For each participant independently, every region keeps only the $k$ connections with the largest absolute connectivity. The resulting edge set is symmetrized by union. The graph depends only on the participant's own data, with no labels. In k-nearest neighbor sparsification (\textit{kNN}) (at edge and node level), the removed connections are also set to zero in the node features (after scaling, i.e., to the training median), so the model sees only the retained connections. We then performed a comparison with an \textit{all-to-all} connectivity, also referred as complete graph in the following text.

\subsection{Training strategy}
\label{subsec:training_strategy}

All models are evaluated using stratified 10-fold nested cross-validation based on the diagnostic label (TD vs.\ ASD), with shuffling and a fixed random seed of $13$. The same fold assignments are used for all models to ensure that all methods are evaluated on identical training and test subjects. In each fold, $90\%$ of the subjects are used for training and the remaining $10\%$ for testing. The entire procedure was repeated three times using different random seeds.

Structural and functional features are standardized using a robust scaler. During hyperparameter optimization, the scaler is fitted using only the training subjects and then applied to the corresponding validation subjects. The fitted scaler is subsequently applied to the test subjects to prevent data leakage.

All models are trained end to end by minimizing a class-weighted binary cross-entropy (BCE) loss with an $L_1$ penalty on the weights of the linear layers,
\begin{equation}
\mathcal{L} = \mathrm{BCE}_{w}(y,\hat{y}) +  \lambda \sum_{\ell} \lVert W_\ell \rVert_1,
\end{equation}
where the positive class is weighted by $w = n_{TD}/n_{ASD}$, computed on the training subjects. 

To reduce overfitting, we employ dropout together with $\ell_1$ regularization or weight decay. Early stopping is used to prevent unnecessary training: $15\%$ of the training subjects are reserved as a validation set, and training stops if the validation loss does not improve for $15$ consecutive epochs, subject to a maximum of $150$ epochs. The model weights corresponding to the lowest validation loss are retained. In addition, the \texttt{ReduceLROnPlateau} scheduler reduces the learning rate by a factor of $0.1$ when the validation loss does not improve for $5$ consecutive epochs.

Hyperparameters are optimized independently for each k-fold using the training set to ensure that the test fold is independent. Optimization is performed using Optuna~\cite{akiba2019} with a Tree-structured Parzen Estimator (TPE) sampler (seed $1$) and a median pruner inactive for the first three trials. Further details on hyperparameter optimization are reported in Appendix \ref{sec:optimization}.

\subsection{Explainability}
\label{subsec:xai}

Model explainability was assessed separately for each of the 10 folds, using the model trained on the corresponding training set to explain predictions for subjects in the held-out test set. Feature attributions were computed at the individual-feature level using SHAP~\cite{lundberg2017}, with the gradient-based \textit{Expected Gradients} explainer. The absolute values of SHAP attributions were used to quantify feature importance.

To obtain a global ranking of feature importance, features were ranked separately within each fold according to their SHAP-based importance. Ranks were then normalized by the total number of features in the corresponding feature set, and the normalized ranks were averaged across the 10 folds. This rank-based aggregation reduces the influence of differences in the absolute magnitude of feature importance across folds. Structural and functional features were ranked and normalized separately, given their substantially different numbers (221 and 5253, respectively), and their contributions were subsequently weighted according to their relative numbers, following previous work~\cite{saponaro2024}. In this work, a feature was considered \textit{crucial} if its normalized importance score fell within the 99th percentile of the corresponding modality (structural or functional).

To investigate differences in feature values between diagnostic groups, each feature was compared between ASD and TD subjects using Welch's $t$-test. Effect sizes were quantified using Cohen's $d$, calculated with the pooled standard deviation and signed according to the difference between ASD and TD (ASD minus TD). Accordingly, positive effect sizes ($d>0$) indicate higher connectivity in ASD (\textit{hyperconnectivity}), whereas negative effect sizes ($d<0$) indicate lower connectivity in ASD (\textit{hypoconnectivity}). Multiple comparisons were corrected separately for structural and functional features using the Benjamini-Hochberg procedure to control the false discovery rate (FDR). Results were considered statistically significant at $q<0.05$.

\section{Results}
\label{sec:results}

\subsection{Performance}
\label{subsec:perfomance_res}

\begin{figure}[!ht]
    \centering
    \includegraphics[width=0.7\linewidth]{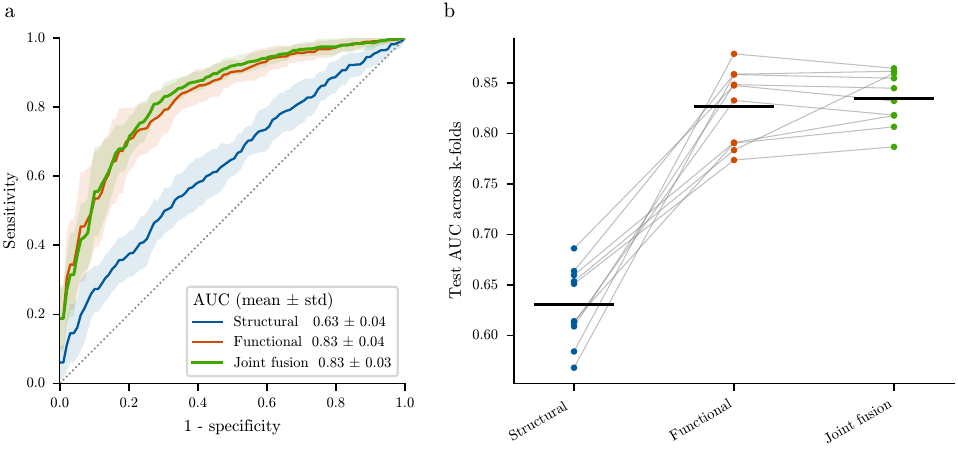}
    \caption{ROC curve (a) and AUC per fold (b) of JF++ graphs relative to the individual structural and functional branches.}
    \label{fig:knn_strict_jfpp_fusion_gain}
\end{figure}

We first assess classification performance of the Joint Fusion ++ model. Specifically, as in~\cite{saponaro2024}, we quantify the contribution of multimodal fusion by comparing the joint model with its structural and functional branches evaluated independently. Figure~\ref{fig:knn_strict_jfpp_fusion_gain} shows that the joint model achieved a mean AUC of $0.83 \pm 0.03$ across the 10 k-folds. The structural branch achieved an AUC of $0.63 \pm 0.04$, whereas the functional branch achieved $0.83 \pm 0.04$. The fusion gain was statistically significant for the structural branch ($+0.21$, 95\% CI [$0.17$, $0.24$]; Wilcoxon $p=0.002$) but not for the functional branch ($95$\% CI [$-0.011$, $0.03$]; $p=0.70$). These results confirm that the predictive performance of JF++ is associated with the functional modality, as reported in~\cite{saponaro2024}. However, the non-significant difference relative to the functional branch does not establish equivalence between the functional branch and the fused model, as structural branch can provide meaningful insights into the model explanation.

To ensure a fair comparison, we reimplemented the JF model of Saponaro et. al~\cite{saponaro2024} using PyTorch and we therefore assessed if our implementation of the JF model reproduces the behaviour reported in the paper. The JF achieves a mean AUC of $0.76 \pm 0.04$, compared with $0.75 \pm 0.04$ for the functional branch and $0.65 \pm 0.04$ for the structural branch. Thus, performance is comparable with the original work. Fusion gain follows results obtained for the JF++ model, suggesting again that the functional branch accounts for most of the predictive performance. 

Then, we assessed the effect of sparsification, comparing the JF++ model that takes as input a sparsified functional graph with one without this sparsification. JF++ with kNN graphs achieved an AUC of $0.83 \pm 0.03$, compared with $0.69 \pm 0.04$ for the complete graph. To investigate whether the improvement could be explained solely by removing connections from the functional input, we also compared JF++ with a control MLP receiving the same kNN sparsified functional input. The MLP achieved an AUC of $0.77 \pm 0.05$ and remains below the proposed model perfomance.

\subsection{Explanability}
\label{subsec:xai_res}

For each modality, we selected the features above the 99th percentile of importance (Section~\ref{subsec:xai}). These are the features that contribute most to separating ASD from TD participants.

\begin{figure}[!h]
    \centering
    \includegraphics[width=\linewidth]{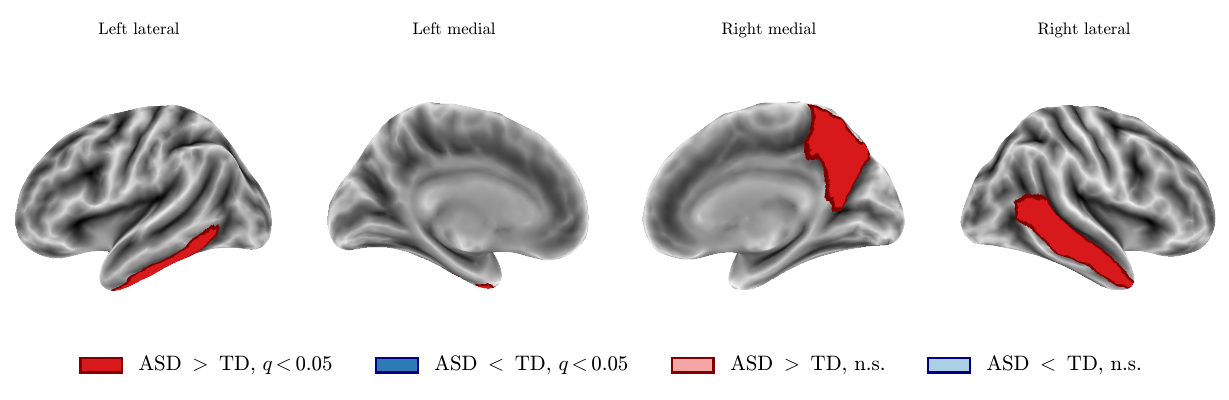}
    \caption{Crucial structural features extracted via SHAP values for JF++ and differ significantly between ASD and TD ($q<0.05$). In the left lateral view, the inferior temporal region is visible, whereas the right medial view highlights the precuneus, and the right lateral view shows the middle temporal region.}
    \label{fig:rois}
\end{figure}

Structural features selected at the 99th percentile of SHAP-based importance for the FT-Transformer model are shown in Figure~\ref{fig:rois}. The most relevant features were Left Inferiortemporal \texttt{ThickStd} ($d=+0.266$, $q=5\times10^{-5}$), Right Precuneus \texttt{ThickStd} ($d=+0.285$, $q=1.3\times10^{-5}$), and Right Middletemporal \texttt{ThickStd} ($d=+0.318$, $q=1.1\times10^{-6}$). These regions belong to distinct but functionally relevant cortical systems. All three features showed positive effect sizes, indicating greater within-region variability in cortical thickness in ASD compared with TD subjects. Higher \texttt{ThickStd} does not necessarily indicate greater cortical thickness, but rather increased spatial heterogeneity of thickness estimates within a region.

\begin{figure}[!h]
    \centering
    \includegraphics[width=0.8\linewidth]{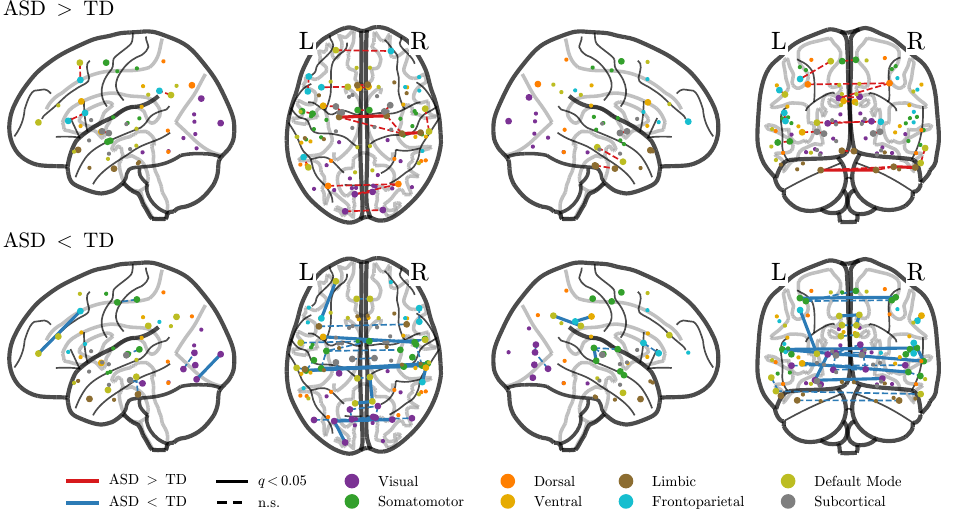}
    \caption{Functional crucial connections for JF++ that differ significantly between ASD and TD ($q<0.05$). Effect sizes reported as Cohen's $d$ on ASD $-$ TD.}
    \label{fig:connections}
\end{figure}

At the $99$\textit{th} percentile of SHAP values on functional connections, only 13 functional connections showed significant differences between ASD and TD subjects, reported in Figure~\ref{fig:connections}. Most connections exhibited negative effect sizes, indicating lower functional connectivity in ASD. The largest effect was observed for the homotopic connection between the left and right postcentral gyri ($d=-0.354$, $q=3\times10^{-8}$), suggesting reduced interhemispheric coupling within the somatomotor network. Additional alterations involved connections between the superior temporal gyrus and planum temporale, as well as interhemispheric connectivity between the left and right precuneus, pointing to differences in auditory and sensorimotor processing and in the default mode network, respectively. Differences were also observed in visual connections involving the occipital fusiform gyrus and occipital pole, and in limbic connections involving the parahippocampal and temporal fusiform regions. Interestingly, these latter connections showed positive effect sizes, indicating increased connectivity in ASD, in contrast to the predominantly negative effects observed elsewhere. Finally, alterations involving the supramarginal gyrus, frontal regions, and insula suggest that connectivity differences also extend to frontoparietal and ventral network interactions.

% Confronto JF e JF++
Finally, we compared the explanations produced by JF and JF++. For structural features, the two models partially agreed: their aggregated importance scores had a Spearman correlation of $\rho=0.38$. Cortical thickness variability in the right middle temporal gyrus ($d=0.32$) was reported as crucial for both of two methods. For functional connectivity, the two models gave different explanations. The correlation between their importance rankings was close to zero ($\rho=-0.05$), and the two sets of 53 crucial connections had no connection in common. JF++ mostly selected interhemispheric and short-range connections. The connection ranked highest by JF, by contrast, linked the right thalamus to the right middle temporal gyrus (\(d=0.43\)). For completeness, we also compared the explanations obtained with our reimplementation of JF with those reported in~\cite{saponaro2024}, and found them to be comparable.

\section{Discussion}
\label{sec:discussion}

% performance
In this study, we proposed a new joint fusion model for studying ASD that uses attention mechanisms and represents functional connectivity explicitly as a graph, which allows the use of GNNs. Our results suggest that graph-based attention models offer two main advantages. With sparsified connectivity graphs, JF++ achieved higher classification performance than JF, with an AUC of $0.84 \pm 0.03$ compared with $0.76 \pm 0.04$. Second, representing the functional connectivity of each participant as a graph of brain regions provides a more direct basis for interpretation.
 
Classifying ASD from ABIDE data remains challenging, and large multi-site studies typically report accuracies of 67-70\%. Abraham et al.~\cite{abraham2017} obtained an accuracy of about 67\% on 871 participants using connectivity features and linear classifiers, and Heinsfeld et al.~\cite{heinsfeld2018} reached about 70\% with a deep neural network. Parisot et al.~\cite{parisot2018} reported an accuracy of 70.4\% (AUC 0.75) with a graph convolutional network, although in their approach the graph represents relationships between participants rather than between brain regions. Using joint fusion of structural and functional features in 1383 male participants, Saponaro et al.~\cite{saponaro2024} reported an AUC of 0.78. The performance of JF++ compares favorably with these results. Direct comparisons, however, are limited: most of these studies report accuracy rather than AUC, and they differ in sample selection, preprocessing, harmonization and validation strategy. In addition, when performance is estimated without an independent test set, as in~\cite{saponaro2024}, it may be overestimated for unseen data. Validation on an external, independent dataset would therefore be an important step to assess the generalizability and biological reliability of deep learning models in future studies.
 
% explainability results
In this context, XAI is essential to assess how a model reaches its decisions and to look beyond classification performance alone. This is especially relevant in ASD research, where many theories have been proposed but a clear research direction has yet to emerge. Normative modeling offers an opportunity in this respect, as it replaces the standard case-control classification with an approach based on a normative distribution, against which individual deviations can be measured. Several studies have applied normative modeling to structural~\cite{bethlehem2020} and functional~\cite{ilioska2026} features from the ABIDE dataset, but data limitations have prevented a clear definition of the normative distribution in these works.
 
% sintesi delle regioni e connessioni rilevanti
The explanations provided by JF++ are largely consistent with previous findings. At the structural level, the most relevant features reflected increased within-region variability of cortical thickness in the left inferior temporal gyrus, the right middle temporal gyrus and the right precuneus. The inferior and middle temporal gyri are involved in higher-order visual processing, semantic representation, and social perception, while the precuneus is a key node of the default mode network, implicated in self-referential processing and social cognition. Their involvement may be related to established alterations in social cognition and information integration in ASD. This finding may reflect alterations in cortical organization, potentially consistent with post-mortem evidence of focal disruptions in cortical lamination in the temporal and prefrontal cortices of children with ASD~\cite{stoner2014}. However, increased thickness variability may also be partly attributable to image-quality effects, as head motion can affect cortical thickness estimates~\cite{reuter2015} and is generally greater in clinical populations. Therefore, these structural features should be interpreted as potential markers of altered cortical morphology, while accounting for possible motion-related confounding. 

At the functional level, most significant connections showed reduced connectivity in ASD, with the largest effect for the homotopic connection between the left and right postcentral gyri. This agrees with previous reports of reduced interhemispheric, and in particular homotopic, connectivity in ASD~\cite{anderson2011,dimartino2014}. The precuneus emerged in both modalities, through its thickness variability and through its interhemispheric connection, which suggests that this default mode network region deserves particular attention in future work~\cite{padmanabhan2017}, as it is involved in self-referential processing and integration of information across distributed brain regions. Increased connectivity in ASD was limited to limbic connections involving parahippocampal and temporal fusiform regions.
 
% Confronto spiegabilità dei due modelli
The comparison between JF and JF++ shows that the explanations depend on the model, particularly for functional connectivity. The structural explanations of the two models were partially consistent, whereas their functional explanations showed differences. The two models also differed in how many of their crucial connections showed significant group differences. In both models, feature rankings showed limited stability across cross-validation folds (structural features: mean $\rho=0.17$ for JF and $\rho=0.11$ for JF++), although JF++ was more consistent than JF for functional features (mean $\rho=0.32$ vs.\ $\rho=0.13$).

% attention as explanation
Moreover, XAI is not limited to post-hoc methods. An active line of research aims to integrate explanations into the model itself. In this respect, attention can serve as an additional source of explanation, and JF++ could be well suited to this approach, since attention weights can be extracted from both of its branches. The use of attention weights as explanations, however, remains controversial. Jain and Wallace~\cite{jain2019} showed that attention distributions can be poorly aligned with other feature-importance measures and that very different attention distributions can lead to similar predictions, which challenges the assumption that attention weights directly reflect the importance of input features. Wiegreffe and Pinter~\cite{wiegreffe2019} argued instead that whether attention counts as an explanation depends on how explanation is defined and on the criteria used to evaluate it. Later work has further stressed that attention weights alone do not guarantee faithful explanations of model predictions, especially when information is transformed across multiple layers~\cite{mylonas2022}. Attention weights are therefore best interpreted as indicators of how information is weighted within the model, and not as direct measures of feature importance or of causal influence on the prediction. Their explanatory value should be evaluated in relation to the model architecture and complemented by independent attribution methods and their additional value in this application may be object of future work.

\section{Conclusion} 

In this work, we presented a new fusion model for the study of ASD. The model combines a GAT, which analyzes functional connectivity, with a FT-Transformer, which processes tabular structural features. The proposed model achieved higher classification performance than our previous work~\cite{saponaro2024}, with an AUC of $0.83 \pm 0.03$ compared with $0.76 \pm 0.04$ for the reimplemented JF model. The analysis of the explanations showed that they depend on both the model and the data, as indicated by the limited overlap with the explanations of the previous model and by their limited stability across cross-validation folds. Although this variability suggests caution when interpreting the explanations, it motivates the development of new models and the systematic comparison of different explanation methods, which may lead to more reliable and meaningful insights into ASD.

\section*{Funding}
% rimaneggiato da articolo teleneurart
This study was funded by the Artificial Intelligence in Medicine (AIM) and AI INFN projects, funded by~INFN-CSN5. % and ...

The study was partially funded by the Italian Ministry of Health, project TELE-NEURART, PSC Ministero Salute---FSC 2014-2020---Traiettoria 2 ``E-Health, diagnostica avanzata, medical devices e mini invasività''---Linea di Azione 2.1 ``Creazione di una rete nazionale per le malattie ad alto \mbox{impatto''---CUP} I53C22001040008. 

\section*{Author contribution}

\section*{Acknowledgment}
% ringraziare AI INFN?

\def\bibsection{\section*{References}}

\bibliographystyle{apsrev4-2}
\bibliography{bibliography}

\appendix

\section{Hyperparameter optimization}
\label{sec:optimization}

As discussed in Section~\ref{subsec:training_strategy}, the hyperparameter optimization was performed using Optuna. A total of $100$ trials are evaluated using an additional stratified 3-fold cross-validation on training set with a fixed seed of $42$. During this search, models are trained for a maximum of $50$ epochs, with early stopping after $6$ consecutive epochs without improvement. The optimization objective is the AUC across the folds. The search space includes layer widths, dropout rates, learning rate, batch size, and optimizer-specific parameters, such as momentum or weight decay or $\ell_1$ regularization. The best configuration identified for each fold is then used to retrain the model on the full training set using the complete training schedule described above. The resulting model is evaluated on the corresponding test fold, and final performance is reported as the mean AUC across the 10 folds.

\end{document}